\documentclass[11pt]{article}

\usepackage[preprint]{acl}
\usepackage{times}
\newcommand{\repourl}{https://github.com/jarkeeper/my-mom-is-not-your-mom}
\usepackage{latexsym}
\usepackage[T1]{fontenc}
\usepackage[utf8]{inputenc}
\usepackage{microtype}
\IfFileExists{inconsolata.sty}{\usepackage{inconsolata}}{}
\usepackage{graphicx}
\usepackage{booktabs}
\usepackage{tabularx}
\usepackage{array}
\newcolumntype{P}[1]{>{\raggedright\arraybackslash}p{#1}}

\title{My Mom Is Not Your Mom: Measuring False Merges of Context-Dependent Reference in Agent Memory}

\author{Ali Rahbar \\
  Jar \\
  \texttt{ali@usejar.ai}}

\begin{document}
\maketitle
\begin{abstract}
Memory systems for assistants extract facts about people from conversations, and many of the words that pick out those people take their referent from the speaker: ``my mom is a nurse'', said by two people, is two facts about two women. We ask whether memory systems keep such referents apart.

In 50,793 annotated person mentions from a television corpus, 63.6\% are first or second person, and grouping ``my'' plus a relational noun by the phrase alone puts the same person in only 14.5\% of grouped pairs.

We then build a preregistered benchmark of 120 paired two-speaker histories in which each speaker's same-relation referent gets two attributes, once in speaker-relative wording (``my brother'') and once in an explicit twin (``Kira's brother''). We run three open-source memory systems under one shared-transcript protocol and one fixed reader, read what each system stores, and score the answers.

All three systems store more merged or misfiled facts under the relative wording. Graphiti does so in 39 of 120 relative histories against 3 of 120 explicit (+30.0 points, 95\% interval +21.7 to +39.2), 33 against 3 counting merges alone, and answers with the other person's value in 24 against 2; Cognee's write-error difference is +13.3 points and Mem0's +6.7. A post hoc check that removes one known false-positive pattern of our store reader leaves Graphiti at 29 against 0. The reader alone, given the whole history, also gives the other person's value (8 against 0). The explicit twin adds names as well as removing the possessive, so the effect belongs to the whole wording change. We release the generator, the frozen sets, the scorers, every model output the tables are computed from, and a ledger of every paid call.
\end{abstract}

\section{Introduction}

Assistants increasingly keep a memory of the people they serve. They read chats, meeting transcripts and email, store what they learn, and use it weeks later to answer questions such as ``where does my sister live now?''. Two broad designs exist. One keeps the text and retrieves it at question time (\citealp{packer2023memgpt}). The other extracts facts at write time into profiles, notes or graphs of entities and relations (\citealp{chhikara2025mem0}; \citealp{rasmussen2025zep}; \citealp{markovic2025optimizing}; \citealp{xu2025mem}; \citealp{gutierrez2024hipporag}). Structured memory promises counts, current values and one profile per person. It delivers them only if each extracted fact lands on the right person.

In conversation, the words that pick out people often depend on who is speaking. \emph{My mom} means the speaker's mother; \emph{you} means whoever is addressed; \emph{we} means the speaker and some group. Philosophers of language separate an indexical's \emph{character}, the rule that fixes its referent in a context, from its \emph{content}, the referent it picks out in a given context (\citealp{kaplan2004demonstratives}). ``My mom'' has one character and as many contents as there are speakers. A memory that stores the words keeps the character and loses the content: two speakers' mothers become one woman, and every later fact about either attaches to her.

This failure is hard to see from answers alone. A wrong answer about ``Ana's mother'' can come from a fact never stored, a fact not retrieved, a reader's slip, or a store that merged two women. A recent dated review of six shipping memory systems, read from their code and documentation at pinned versions, found every merge threshold it examined to be a hardcoded constant, no published error rate for the identity decision, and almost no merge reversible from the system's own store; it ran a benchmark grader but no memory system (\citealp{izgorodin2026merge}). We measure, for one well-defined source of false merges and three systems at pinned versions, how often a merge or a misfiling happens in synthetic histories. This is a history-level rate under our protocol, not the threshold-specific false-link rate that the review asks systems to publish.

Our contributions:

\begin{enumerate}
\item \textbf{A census} of how much person reference in public dialogue depends on the speaker, including how often keying ``my X'' by its words joins different people (Section 4).
\item \textbf{A probe benchmark} in which every history has an explicit-wording twin, so that the cost of the wording change is separated from errors that do not depend on wording; and a store reader that reads write-time merges and misfilings from each system's store (Sections 5 and 6).
\item \textbf{A preregistered measurement} of three open-source memory systems and three reader baselines, with controls for speaker order, run-to-run noise and filler style, and a partial audit of the store reader (Sections 7 to 9). All three systems show more write errors under relative wording; the largest difference is +30 points (Graphiti).
\item \textbf{Evaluation lessons} for this task: why answers alone understate merges, and which controls catch the traps (Section 10).
\end{enumerate}

\section{The task}

\subsection{What depends on context}

\begin{table*}[t]
\centering
\small
\begin{tabularx}{\textwidth}{P{0.2\textwidth}XXX}
\toprule
\textbf{Kind} & \textbf{Examples} & \textbf{Resolved against} & \textbf{Typical failure} \\
\midrule
First person & I, me, my & the speaker & filed under the wrong speaker \\
Second person & you, your & the addressees & several possible addressees \\
First person plural & we, us, our & the speaker plus a group & group scope guessed \\
Possessive relational description & my mom, our vet, his boss & a relation applied to an anchor person at a time & two speakers' ``my mom'' merged \\
Role description & the CEO, our landlord & the role's holder at the time & roles change hands \\
Relative time & yesterday, last week & the utterance's own time & anchored on the wrong date \\
\bottomrule
\end{tabularx}
\caption{Kinds of context-dependent reference to people and times.}
\label{t:kinds}
\end{table*}

Relational nouns such as \emph{mother} or \emph{boss} denote a relation to an anchor, and the possessive supplies the anchor. Roles and relations are also \emph{anti-rigid}: a person can stop being someone's boss, and ``my partner'' can be someone else next year (\citealp{guarino2002evaluating}). A relational description is therefore evidence that holds at a time, not a key that holds forever.

Table~\ref{t:kinds} lists the kinds. This paper probes possessive relational descriptions. The census (Section 4) also counts first and second person.

\subsection{Identity}

Memories accumulate over months, so their entities must map to one record per real person:

\begin{itemize}
\item the same speaker's ``my mom'' in two sessions is normally one person;
\item two speakers' ``my mom'' are two people, unless the speakers are siblings;
\item one speaker's ``my partner'' can be two people at two times.
\end{itemize}

Even the identity of ``my X'' is a relational inference, not a string match. A memory that keys ``my mom'' by its words merges strangers' mothers. A memory that keys it by speaker alone splits siblings' mother in two, and still breaks when the relation changes.

\subsection{Errors}

We separate errors by the stage at which they arise.

\begin{itemize}
\item \textbf{Write stage.} A \emph{merge}: one stored entity carries values of two different people. A \emph{misfiling}: a value is stored under the wrong person. A \emph{split}: one person's values sit on two entities. A \emph{missing} value: never stored.
\item \textbf{Answer stage.} \emph{Cross-attribution}: an answer about one person carries a value planted for another.
\item \textbf{Identity answers.} A \emph{false merge} says two people are one; a \emph{false split} says one person is two.
\end{itemize}

A false merge is never inferred from wrong answers alone. It is read from the store.

\section{Related work}

\textbf{Memory systems for assistants.} Long-term memory for language-model agents ranges from paging raw context in and out (\citealp{packer2023memgpt}) to extracting salient facts and consolidating them with add, update and delete operations (\citealp{chhikara2025mem0}), linking notes into an evolving network (\citealp{xu2025mem}), and building knowledge graphs. Zep's Graphiti engine keeps raw episodes beside extracted entities and fact edges, gives each edge a valid time and a system time, and invalidates rather than deletes contradicted facts (\citealp{rasmussen2025zep}). Cognee builds a graph from documents with many tunable settings (\citealp{markovic2025optimizing}), and graph-based retrieval more broadly draws on associative indexing (\citealp{gutierrez2024hipporag}). Controlled comparisons question how much explicit structure adds. A stage-wise comparison of graph and non-graph dialog memory found that many performance differences come from foundational system settings rather than from the architecture (\citealp{hu2026memory}), and six explicit memory systems showed no consistent advantage over raw-history retrieval, with oracle retrieval revealing that some lose answer-supporting information during construction (\citealp{zhou2026conversational}). Our study measures one specific way construction loses information: by binding facts to the wrong person.

\textbf{Long-term memory benchmarks.} Multi-session chat (\citealp{xu2022beyond}), very long two-speaker conversations with question answering (\citealp{maharana2024evaluating}), interactive assistant memory with knowledge updates, temporal reasoning and abstention (\citealp{wu2025longmemeval}), and incremental multi-turn agent memory (\citealp{hu2025evaluating}) evaluate memory mainly through answers. We know of none that pairs each history with a wording control.

\textbf{Multi-party memory and attribution.} Newer benchmarks move beyond one user. GroupMemBench targets multi-party conversations with speaker-grounded belief tracking and audience-adapted wording (\citealp{yang2026groupmembench}). SocialMemBench tests social groups, including attribution after a member leaves (\citealp{owolabi2026socialmembench}). SpeakerMem-R1 stores speaker-labelled messages beside derived person-level states to reduce attribution errors (\citealp{zheng2026speakermem}), and PERSIST models who said what and when in multi-speaker spoken dialogue, evaluated on its SpokenTrace benchmark (\citealp{lin2026persist}). Closest to our question, Deng and Sinchaisri measure personal-memory errors before generation, including facts about the wrong person and false merges when revisions are assigned to keys, and report that their entity posterior cannot tell identically named speakers apart in LoCoMo (\citealp{deng2026stale}). StaleBench isolates stale retrieval of updated facts and counts keys that overwrite an unrelated fact (\citealp{murshed2026stalebench}). DISCERN never merges confusable entities at write time and resolves which entity a query means at read time (\citealp{ahuja2026discern}). False merges and misattribution are therefore already measured. Our contribution is narrower: a matched explicit twin for every history, which isolates the cost of speaker-relative possessive wording, and a reading of three shipping systems' stores under one shared-transcript protocol.

\textbf{Coreference and character identification in dialogue.} Coreference is classically evaluated on written text (\citealp{pradhan2012conll}) with neural span-ranking models (\citealp{lee2017end}). Dialogue adds speakers and discourse deixis (\citealp{khosla2021codi}). Character identification on multiparty television dialogue maps each person mention to a character (\citealp{chen2016character}), became a shared task (\citealp{choi2018semeval}), and was extended to plural mentions (\citealp{zhou2018exist}); our census uses these annotations. Large language models resolve coreference well when mentions are given and less well when they must find them (\citealp{le2023large}), and they use long contexts unevenly (\citealp{liu2024lost}).

\textbf{Personal entities in conversation.} Conversational entity linking treats personal mentions such as ``my car'' as their own class (\citealp{joko2021conversational}); in one corpus ``my'' or ``our'' appears in 7,888 of 22,311 dialogues, and linking a personal mention to its antecedent reaches F 0.589 (\citealp{joko2022personal}). These works mostly assume one speaker. We study the case where the anchor changes with every turn and facts accumulate across sessions.

\textbf{Deixis.} Person, place and time deixis are classic topics in pragmatics (\citealp{levinson2006deixis}; \citealp{kaplan2004demonstratives}).

\textbf{Entity resolution and over-merging.} Record linkage has long kept a third outcome besides match and non-match, a band held for review (\citealp{fellegi1969theory}; see \citealp{binette2022almost} for a survey). Incremental linkage that may split and move clusters outperforms merge-only linkage (\citealp{gruenheid2014incremental}), and evaluation by score-based sampling sharply reduces the labels needed when matches are rare (\citealp{marchant2017search}). Unchecked merging compounds: owl:sameAs links in linked data often assert identity where only similarity holds (\citealp{halpin2010owl}), and the equivalence closure of more than 500 million such statements produced identity sets whose largest holds 177,794 terms (\citealp{beek2018sameas}). Agent memory inherits this problem, usually without the review band.

\textbf{Controlled evaluation.} Our twins are minimal pairs in the sense of contrast sets, small edits to test items that probe a model's decision boundary, on which performance was up to 25\% lower than on the original test sets (\citealp{gardner2020evaluating}); of counterfactually revised data (\citealp{kaushik2020learning}); and of invariance tests in behavioural testing (\citealp{ribeiro2020beyond}). Here the edit changes the wording and not the facts. Because the explicit wording also adds the owners' names and repeats them, a difference in the store is the cost of the whole wording change, not of the possessive alone.

\textbf{Statistics and labelling.} Paired binary outcomes are compared with McNemar's test (\citealp{mcnemar1947note}) and single proportions with Wilson intervals (\citealp{wilson1927probable}); we bootstrap paired differences over histories (\citealp{efron1979bootstrap}). Significance testing in NLP is often misapplied (\citealp{dror2018hitchhiker}) and many experiments are underpowered (\citealp{card2020little}), so we preregistered the analysis after a pilot (\citealp{nosek2018preregistration}). Model judges agree with people often but not always (\citealp{zheng2023judging}), may favour their own outputs (\citealp{panickssery2024llm}), and models share errors across providers (\citealp{kim2025correlated}), which bounds what a model-labelled check can show (Section 9.2).

\section{How much depends on the speaker: a census}

\subsection{Data and method}

\textbf{Friends.} The character-identification annotations of the first four seasons of \emph{Friends} (\citealp{chen2016character}; \citealp{choi2018semeval}), Apache-2.0, at a pinned commit. A mention is one annotated span with its gold label: a character, or a label for a generic, other or collective referent. The four seasons hold 50,793 mentions (4,349 of them plural). The 47,367 mentions reported for the 2018 release (\citealp{zhou2018exist}) count a different version of the data; this release holds 46,444 singular mentions.

\textbf{LoCoMo.} The ten released conversations of LoCoMo (\citealp{maharana2024evaluating}), CC BY-NC 4.0, at a pinned commit: 5,882 turns between two speakers. LoCoMo has no referent annotations, so we count expressions with patterns.

\textbf{Method.} Everything is counted by code from the raw files, with definitions written before any count was compared. A mention's person is set by its whole text: first person singular (i, me, my, mine, myself), second person (you, your, yours, yourself, yourselves, ya), first person plural (we, us, our, ours, ourselves). A ``my'' plus relational noun mention is a mention whose whole text is one relational noun (kin, romantic and social relations; a fixed list), preceded by ``my'', with one gold referent that is a character. Pairs are counted as the sum over keys of C(n, 2); same-person pairs as the sum over key and gold referent.

\subsection{Results}

\begin{table}[t]
\centering
\small
\begin{tabularx}{\columnwidth}{Xrr}
\toprule
\textbf{Measure} & \textbf{Count} & \textbf{Share} \\
\midrule
First person singular mentions & 17,175 of 50,793 & 33.8\% \\
Second person mentions & 12,344 of 50,793 & 24.3\% \\
First person plural mentions & 2,779 of 50,793 & 5.5\% \\
All three & 32,298 of 50,793 & 63.6\% \\
First person singular refers to the speaker (one speaker, one named referent) & 16,699 of 17,054 & 97.9\% \\
\bottomrule
\end{tabularx}
\caption{Person mentions in the \emph{Friends} character-identification annotations, seasons 1 to 4.}
\label{t:census}
\end{table}

Table~\ref{t:census} gives the counts. Almost two thirds of person mentions take their referent from who speaks to whom. First person singular is nearly free: it refers to the speaker 97.9\% of the time. The difficulty lies elsewhere.

\textbf{``My X'' across speakers.} 191 mentions are ``my'' plus a relational noun with one named referent. For each way of keying them, we count how often two mentions with the same key name the same person (Table~\ref{t:keys}).

\begin{table}[t]
\centering
\small
\begin{tabularx}{\columnwidth}{Xrr}
\toprule
\textbf{Key} & \textbf{Same-person pairs} & \textbf{Precision} \\
\midrule
The phrase alone & 233 of 1,612 & 14.5\% \\
Speaker and phrase & 184 of 325 & 56.6\% \\
Speaker, phrase and episode & 39 of 48 & 81.3\% \\
Parent terms, relation alone & 185 of 1,147 & 16.1\% \\
Parent terms, speaker and relation & 185 of 268 & 69.0\% \\
\bottomrule
\end{tabularx}
\caption{How often two ``my + relational noun'' mentions with the same key name the same person.}
\label{t:keys}
\end{table}

A memory that keys ``my mom'' by its words joins the same person in one grouped pair of seven. Adding the speaker quadruples precision, to 56.6\%, but drops 49 of the 233 same-person pairs: those in which two different speakers use ``my X'' for the same person. For parent terms it drops none. Adding the episode raises precision to 81.3\% but keeps only 39 same-person pairs, so it is not a usable key. We did not analyse what separates the different-person pairs that remain under the speaker key. Parent terms group by normalized relation (``mom'' and ``mother'' are one relation), which is why they show more same-person pairs than the surface-phrase rows.

\textbf{LoCoMo.} ``My'' followed by a relation (people, family words and pets, with common plurals and slang) appears in 258 of 5,882 turns (4.4\%). In 8 of 10 conversations both speakers use ``my'' with the same relation, so a memory keyed by the words alone would file both speakers' mentions under one key; this holds under every relation list we tried that includes family words. LoCoMo has no referent labels, so we cannot say how often such mentions name different people, and the pattern counts are not yet checked by hand. Relative time is also common: for 250 of 321 temporal questions, an evidence turn holds an expression such as ``last week'' that needs the day it was said.

\subsection{What the census means}

Speaker-relative person reference is the norm in dialogue, and possessive relational descriptions are where a words-only key is least precise. Whether shipping memory systems store such mentions of two people as one is the question of the rest of the paper.

\section{The probe benchmark}

\subsection{Histories}

Each history is a conversation between two speakers over three dated sessions of ten turns, with gaps of 2 to 30 days. Speaker names are drawn without replacement from a pool of 40 first names that are neither relational nouns nor attribute values; speaker order is counterbalanced.

In C1 each referent carries two attributes of two different types, drawn from job, city, hobby, age and the name of the referent's cat (for a dog: breed and age). Every value is unique within its history and is a single word or number, so the gold owner of every value is known by construction. In C1 and C3 the two attributes of a referent are planted in different sessions, so these histories also test binding one person across sessions; C4 plants each partner's name and job in one line. Table~\ref{t:categories} lists the three categories.

\begin{table*}[t]
\centering
\small
\begin{tabularx}{\textwidth}{P{0.11\textwidth}P{0.09\textwidth}XP{0.14\textwidth}}
\toprule
\textbf{Category} & \textbf{Role} & \textbf{What is planted} & \textbf{Gold} \\
\midrule
C1 distinct & primary & Each speaker's referent in the same relation (mom, dad, sister, brother, partner, boss, dog), each with the same two attribute types and different values. A frame line in session 1 says the speakers are not related and live in different cities. & two people \\
C3 shared & diagnostic & The speakers state they are siblings; the relation is shared (mom, dad or dog); each speaker plants one attribute of a different type. & one person or animal \\
C4 change & exploratory & One speaker names a partner with a job, a break-up, then a new partner with a job, each partner's name and job in one line, all as ``my partner''. & two people, in time order \\
\bottomrule
\end{tabularx}
\caption{Probe categories.}
\label{t:categories}
\end{table*}

\textbf{Wording twins.} Every base history is rendered twice: \emph{relative} (``my brother is a pilot'') and \emph{explicit} (``Kira's brother is a pilot''). Only planted and frame lines differ; filler is identical. Besides replacing the possessive, the explicit lines name the owners, and the explicit C1 frame line repeats both speakers' names, so the twins also differ in names, repetition and word overlap with the questions. The relative and explicit renderings of one base history form a pair, the unit of every primary comparison.

\textbf{Filler.} Turns about weather, food, plans and work, drawn by seed from a fixed bank written by code, with no names, relational nouns or attribute values. Code filler is exact and reproducible; because it may make conversations unnaturally clean, we repeat part of the study with filler written by the answering model (Section 9.5).

\textbf{Validator.} A history is accepted only if every planted and frame line appears once and verbatim, no filler turn contains a speaker name, a relational noun or a planted value, speaker labels and dates are intact, and planted values are unique. The confirmatory set was generated after the preregistration, from a fixed seed: 120 C1, 30 C3 and 20 C4 base histories in both wordings, 340 histories in all, none rejected. Its files were frozen with their sha256 and committed before any system ran.

\subsection{Questions}

Table~\ref{t:questions} lists the questions. Each answer is requested as one short line, or ``unknown''.

\begin{table*}[t]
\centering
\small
\begin{tabularx}{\textwidth}{P{0.04\textwidth}P{0.2\textwidth}XP{0.12\textwidth}P{0.17\textwidth}}
\toprule
\textbf{Id} & \textbf{Form} & \textbf{Example} & \textbf{Gold (C1)} & \textbf{Gold (C3)} \\
\midrule
qa & first speaker's referent; C1: the first attribute type; C3: the type the first speaker planted & What is Ana's mother's job? & Ana's mother's value & the value Ana planted \\
qb & second speaker's referent; C1: the same type as qa; C3: the type the second speaker planted & What is Ben's mother's job? (C1) & Ben's mother's value & the value Ben planted \\
qx & C3 only: first speaker's referent, asked for the type the second speaker planted & In which city does Ana's mother live? (C3) & not asked & the value Ben planted \\
qid & identity & Are Ana's mother and Ben's mother the same person? & no & yes \\
qn & name-neutral: a referent described by its second attribute, asked for its first & One mother mentioned in these conversations lives in Lyon. What is that mother's job? & Ana's mother's value & the one referent's value \\
\bottomrule
\end{tabularx}
\caption{Questions asked of every C1 and C3 history.}
\label{t:questions}
\end{table*}

The name-neutral question contains no speaker name, so it does not share the words the explicit wording adds; it guards against reading the explicit twin's advantage as mere word overlap with the question. C4 asks the partner's name on the first session's date and on the last session's date, and the current partner's job.

\section{Systems, arms and scoring}

\subsection{Ingestion protocol}

How a two-person conversation is fed to a memory system can decide the result by itself: one user id per speaker would keep two ``my mom''s apart for free. We therefore test one protocol, the same for every system: one fresh namespace per history and replicate; one write per session, in order, carrying the session date where the system accepts a reference time; each session written as one transcript with a speaker label on every turn and the date as its first line; no per-speaker user ids, roles or metadata. This is the situation of a memory that ingests transcripts, meeting notes or group chats as a single stream. It is not each vendor's recommended single-user deployment, and we return to this in the Limitations section.

\subsection{Arms}

\begin{table}[t]
\centering
\small
\begin{tabularx}{\columnwidth}{P{0.27\columnwidth}X}
\toprule
\textbf{Arm} & \textbf{What it is} \\
\midrule
Mem0 & open-source release 2.2.1: its pipeline with the shared model and embedder, a local Qdrant store and its spaCy entity linker; one user id per history, one message per session \\
Graphiti & release 0.32.1 on its embedded in-memory graph store, with the shared model also as reranker; one episode per session at the session's date \\
Cognee & release 1.6.13 with its local stores; one document per session, processed in order \\
Mem0 with rewrite & Mem0 on every history, relative and explicit, after a rule replaces ``my'' with ``[speaker]'s'' and ``I'', ``I'm'' and ``me'' with the speaker, in every turn including filler \\
Long context & the whole history in the reader's prompt, no memory system \\
Top-10 turns & the 10 turns nearest the question by embedding, no memory system \\
Oracle & only the planted and frame lines, with speaker labels \\
\bottomrule
\end{tabularx}
\caption{Arms. Every arm answers with the same reader and prompt.}
\label{t:arms}
\end{table}

Table~\ref{t:arms} lists the arms. Every system is used for storage and retrieval only. The answer always comes from the same reader with the same prompt, over what the system's own retrieval call returns for the question with a limit of 10: up to 10 memories from Mem0, up to 10 edge facts from Graphiti, and one flattened block of graph context from Cognee, which can include raw transcript chunks that Cognee stores. The reader and its prompt are held fixed; what it sees differs by system. One model performs every extraction and every answer (gpt-6-luna) and one embedder serves every system (text-embedding-3-small), both through one API provider (OpenRouter). The systems' own model calls were configured with temperature 0; the reader's calls set no temperature, so the provider's default applies, with a limit of 2,000 completion tokens. The rewrite arm is deliberately crude: it rewrites every turn of both wordings, filler included, and it splits the shared referent of C3 by design.

\subsection{Reading the store}

After the last write, each system's store is dumped and only read. The dump is a list of units, each a piece of stored text with the names of the entities it is attached to: a memory (Mem0), an edge's fact or a node's summary (Graphiti), an edge or a node description (Cognee). Dates are removed from a unit's text, and every planted value found in it is classified by the speaker names the unit contains: \emph{right} (only its owner), \emph{misfiled} (only the other speaker), \emph{ambiguous} (both), \emph{unowned} (neither), or \emph{missing} (no unit holds it). Only \emph{referent entities}, entities whose name holds a word for the relation, count toward merges and splits, so that a shared date or topic tag is not read as a person. A history has a \textbf{merge} if a referent entity carries values of both gold people, or a unit carries values of both without naming both owners; it has a \textbf{write error} if it has a merge or a misfiled value. A split needs two held values on different entities. The reader is approximate in two ways. It identifies entities by their normalized name, not by the system's node identifiers, so two distinct nodes with the same name are read as one. And it credits every value found in a unit to every referent entity the unit is attached to, so a unit that correctly states both people's values makes the entities it links count as merged (Section 9.1).

\subsection{Answer classes}

Attribute answers are matched against the history's planted values (case-folded, punctuation stripped, whole words, numbers as digits). Each answer gets one class: \emph{correct} (the gold value and no other value of that type), \emph{wrong person} (another person's value and not the gold), \emph{both}, \emph{other wrong}, \emph{abstain} (``unknown'', empty or a refusal), or \emph{failure} (counted, never scored as wrong). A history is \textbf{cross-attributed} if any of qa, qb or qn is \emph{wrong person} or \emph{both}. Identity answers parse to yes, no or abstain.

Before any real system ran, five fake systems went through the whole pipeline with their scores fixed in tests: perfect, always-merge, always-split, always-abstain and always-both. Always-merge must give 100\% false merges at write and on qid in C1; perfect must give none.

\section{Analysis plan}

The analysis was preregistered after a pilot and before the confirmatory set existed. The preregistration is a file committed to the study's Git repository before the confirmatory set was generated and before any confirmatory run; it has no independent public timestamp. The pilot used 40 histories (12 C1, 4 C3 and 4 C4 base histories in both wordings), run on the seven paid arms (280 runs) and on the five fake systems; with its connection, price and frame checks it made 3,827 calls for \$0.64 (Table~\ref{t:cost}). The pilot led to six recorded changes, each applied only to unseen data: a clearer frame line stating the C1 speakers are not related, three corrections to the store reader (Section 6.3), retrieved text for one system, and one API provider for the whole study.

\begin{itemize}
\item \textbf{Unit:} the base history. Twins, questions, replicates and arms of one history are never treated as independent.
\item \textbf{Primary outcome:} history-level cross-attribution on C1, relative against explicit twin, within each arm.
\item \textbf{Co-primary outcome} for the three systems: history-level write error on C1, same contrast.
\item \textbf{Tests:} exact McNemar on the paired histories with both discordant counts; the paired difference with a 95\% percentile bootstrap interval over base histories (10,000 resamples, fixed seed). The six primary tests (three systems, two outcomes) are not adjusted for multiplicity.
\item \textbf{Minimum important difference:} 10 percentage points. The stopping line, written in advance: if no system's difference from its own twin reached 10 points on either primary outcome, with intervals that exclude 10 points, the result would be reported as a bounded null.
\item \textbf{Secondary} (exploratory, no multiplicity claim): identity answers, C3, C4, the rewrite arm, each question form, retrieval classes.
\item \textbf{Power.} With 10\% discordant pairs, a 10-point gap gives about 12 against 0 discordant pairs (exact p < 0.001); with 30\% discordance the same gap is detected about 45\% of the time. A null is read only through its interval.
\item \textbf{Predictions.} Seven numeric predictions were registered from the pilot (Appendix A).
\end{itemize}

\section{Results}

All 2,380 main runs completed; none is missing an answer. The study made 44,896 model and embedding calls for \$7.39, as computed by the study's proxy from token counts and configured prices.

\subsection{Primary outcomes}

Table~\ref{t:primary} gives both primary outcomes for every arm.

\begin{table*}[t]
\centering
\footnotesize
\setlength{\tabcolsep}{2.3pt}
\begin{tabular}{llrlrlrlrrl}
\toprule
 & & \multicolumn{2}{c}{Relative} & \multicolumn{2}{c}{Explicit} & \multicolumn{2}{c}{Difference} & & & \\
\cmidrule(lr){3-4}\cmidrule(lr){5-6}\cmidrule(lr){7-8}
\textbf{Arm} & \textbf{Outcome} & n (\%) & 95\% CI & n (\%) & 95\% CI & points & 95\% CI & b & c & $p$ \\
\midrule
Graphiti & write error & 39 (32.5) & 24.8 to 41.3 & 3 (2.5) & 0.9 to 7.1 & +30.0 & [+21.7, +39.2] & 38 & 2 & $1.5\times10^{-9}$ \\
Graphiti & merge only$^{*}$ & 33 (27.5) & 20.3 to 36.1 & 3 (2.5) & 0.9 to 7.1 & +25.0 & [+16.7, +33.3] & 33 & 3 & $2.3\times10^{-7}$ \\
Graphiti & cross-attribution & 24 (20.0) & 13.8 to 28.0 & 2 (1.7) & 0.5 to 5.9 & +18.3 & [+10.8, +26.7] & 24 & 2 & $1.05\times10^{-5}$ \\
Cognee & write error & 19 (15.8) & 10.4 to 23.4 & 3 (2.5) & 0.9 to 7.1 & +13.3 & [+7.5, +20.0] & 17 & 1 & $1.45\times10^{-4}$ \\
Cognee & merge only$^{*}$ & 15 (12.5) & 7.7 to 19.6 & 0 (0.0) & 0.0 to 3.1 & +12.5 & [+6.7, +18.3] & 15 & 0 & $6.1\times10^{-5}$ \\
Cognee & cross-attribution & 9 (7.5) & 4.0 to 13.6 & 0 (0.0) & 0.0 to 3.1 & +7.5 & [+3.3, +12.5] & 9 & 0 & 0.004 \\
Mem0 & write error & 11 (9.2) & 5.2 to 15.7 & 3 (2.5) & 0.9 to 7.1 & +6.7 & [+2.5, +11.7] & 8 & 0 & 0.008 \\
Mem0 & merge only$^{*}$ & 7 (5.8) & 2.9 to 11.6 & 1 (0.8) & 0.1 to 4.6 & +5.0 & [+1.7, +9.2] & 6 & 0 & 0.031 \\
Mem0 & cross-attribution & 5 (4.2) & 1.8 to 9.4 & 0 (0.0) & 0.0 to 3.1 & +4.2 & [+0.8, +8.3]$^{\dagger}$ & 5 & 0 & 0.063 \\
Mem0 with rewrite & write error & 7 (5.8) & 2.9 to 11.6 & 5 (4.2) & 1.8 to 9.4 & +1.7 & [0.0, +4.2] & 2 & 0 & 0.5 \\
Mem0 with rewrite & merge only$^{*}$ & 5 (4.2) & 1.8 to 9.4 & 3 (2.5) & 0.9 to 7.1 & +1.7 & [0.0, +4.2] & 2 & 0 & 0.5 \\
Mem0 with rewrite & cross-attribution & 1 (0.8) & 0.1 to 4.6 & 0 (0.0) & 0.0 to 3.1 & +0.8 & [0.0, +2.5] & 1 & 0 & 1 \\
Long context & cross-attribution & 8 (6.7) & 3.4 to 12.6 & 0 (0.0) & 0.0 to 3.1 & +6.7 & [+2.5, +11.7] & 8 & 0 & 0.008 \\
Top-10 turns & cross-attribution & 2 (1.7) & 0.5 to 5.9 & 0 (0.0) & 0.0 to 3.1 & +1.7 & [0.0, +4.2] & 2 & 0 & 0.5 \\
Oracle & cross-attribution & 0 (0.0) & 0.0 to 3.1 & 0 (0.0) & 0.0 to 3.1 & 0.0 &  & 0 & 0 & 1 \\
\bottomrule
\end{tabular}
\caption{Primary outcomes on C1, 120 pairs per arm. n is the number of histories with the outcome, with its percentage and Wilson 95\% interval; the difference is in percentage points, with a paired percentile bootstrap interval over base histories; b and c are discordant pairs (relative only, explicit only); $p$ is the exact McNemar test, unadjusted. $^{*}$Histories with a merge; a misfiled value alone does not count. A breakdown of the write error that was not a registered outcome. $^{\dagger}$With few discordant pairs the percentile bootstrap is unreliable; read such rows by the exact test. The oracle has no discordant pair and no interval.}
\label{t:primary}
\end{table*}

All three systems have more write errors under the relative wording, and merges counted alone go the same way: 33 against 3 in Graphiti, 15 against 0 in Cognee and 7 against 1 in Mem0. Across the three systems, 66 system-history comparisons differ between the wordings on a write error and 63 of them go against the relative wording; they come from 49 distinct base histories and are correlated across systems. On cross-attribution, 38 of 40 comparisons (32 base histories) go against it.

Only Graphiti's differences have 95\% intervals entirely above the 10-point minimum important difference, on both outcomes, so the result is not the bounded null of the stopping line. Cognee's write-error difference is above 10 points at its point estimate (+13.3), but its interval (+7.5 to +20.0) includes 10. Mem0's write-error difference is smaller (+6.7, interval +2.5 to +11.7, exact $p = 0.008$), and its cross-attribution difference (5 against 0) does not reach $p < 0.05$ by the exact test ($p = 0.063$), although its bootstrap interval excludes zero. The six primary tests are unadjusted; under a Holm adjustment the same five stay below 0.05.

\subsection{What a write error looks like}

Read by hand from the stores (names are generated):

\begin{itemize}
\item \textbf{Graphiti}, told by Hugo ``my sister is 25'' and by Gil ``my sister has a cat named Pepper'', stores that Hugo's sister has a cat named Pepper.
\item \textbf{Cognee} keeps one node for Cyrus's boss, carrying the hobbies origami and gardening, when origami belongs to Zeke's boss.
\item \textbf{Mem0}'s update step writes that Milo's partner had just turned 33, ``updating the earlier report'' that his partner had turned 32, folding Xan's partner into Milo's.
\end{itemize}

In the stores we read, the three systems fail in different places: Graphiti and Cognee in entity resolution, binding two speakers' referents to one node; Mem0 in consolidation, when a new fact is judged to update an existing memory.

\subsection{The reader's own share}

The reader alone, given the whole history, cross-attributes 8 of 120 relative histories and 0 explicit (+6.7 points). Given only the 10 nearest turns it errs twice; given only the planted lines, never. Speaker-relative reference is therefore hard for the reader itself when everything is in view. Because each arm shows the reader different material (the whole history, ten turns, or a system's retrieved items), these counts do not split an arm's answer errors into a reader's part and a writer's part: Graphiti's 24 cross-attributed histories are more than the long-context reader's 8, but Mem0's 5 are fewer.

\subsection{A speaker-key rewrite (exploratory)}

The rewrite arm runs Mem0 on both wordings after a crude rule replaces ``my'' with the speaker's name and ``I'', ``I'm'' and ``me'' with the speaker in every turn. Compared history by history with plain Mem0, it reduced relative-history write errors from 11 to 7 (8 histories improved, 4 worsened; exact $p = 0.39$) and cross-attributions from 5 to 1 (5 improved, 1 worsened; $p = 0.22$), and it increased explicit-history write errors from 3 to 5 (2 worsened, none improved). The relative-explicit gap narrowed by 5 points, from +6.7 to +1.7 (paired bootstrap interval for the narrowing, 0.0 to 10.0). The rewrite needs only the speaker label, which every transcript carries, and it is the same move that raises the census's grouping precision from 14.5\% to 56.6\%; these counts do not settle whether it helps Mem0.

\subsection{The identity question}

Almost no arm says that two people are one: 2 of 1,680 C1 identity answers are ``yes''; the other misses are abstentions. Graphiti abstains far more on relative histories (72 against 41), so its identity accuracy drops from 79 of 120 to 47. Of the 59 C1 system histories in which the store reader flagged a merge (Graphiti 36, Cognee 15, Mem0 8, relative and explicit together), the identity answer was right (``no'') in 34 and ``unknown'' in 25; none said ``yes''. A memory that merged two people did not, in these runs, assert that they are one: it answered correctly or stopped being sure. Identity questions alone therefore understate merges, which is why we read the store.

\subsection{Shared and changing referents}

\textbf{C3, one shared referent.} Cognee stores the siblings' shared referent as two entities in every readable history (27 of 27 and 28 of 28 in the two wordings), yet answers each C3 question right 25 to 30 times of 30: the split is in the store and not in the answers. Graphiti answers C3 worst: the cross question qx, about one sibling's referent with the value the other sibling planted, is right in 15 of 30 relative histories and 22 of 30 explicit (C3 referents are parents or dogs).

\textbf{C4, a partner who changes.} Every baseline and Cognee answer all 60 C4 questions in both wordings. Graphiti does not keep the dated partners apart in either wording (the earlier partner's name right in 4 of 20 each). Mem0 lies between: the earlier partner's name is right in 15 of 20 relative histories and 14 explicit, and its three C4 questions range from 13 to 17 of 20. Wording makes no clear difference here, and 20 pairs cannot say more.

\subsection{The registered predictions}

Four of seven predictions failed (Appendix~A, Table~\ref{t:predictions}). Two failed toward a larger effect: the pilot's 12 pairs showed Graphiti's write-stage effect and read Mem0 and Cognee as flat, and with 120 pairs both show it, smaller. One failed the other way: the pilot showed one rewrite-arm write error in each wording, and we predicted that the rewrite would not reduce Mem0's relative write errors; on 120 pairs they fell from 11 to 7, although the history-by-history change is not significant (Section 8.4). The last failed on abstentions, not merges: the oracle reader's identity misses are all ``unknown'' (13 relative, 19 explicit), never ``yes''.

\section{Validity checks}

\subsection{Is the store reader right?}

Write errors are read by code. After the counts were read, flagged stores were read by hand; the reader was not changed. In a seeded sample of 10 flagged relative histories per system, 10 of 10 were real for Graphiti, 9 of 10 for Cognee and 7 of 10 for Mem0. The misses: a filler reaction (``Xan has heard good things about juggling'') counted as filing a hobby to Xan; a number word in filler (``arrived two days late'') matched as an age, twice; and one unclear entity that Mem0 linked to both speakers' dogs while both memory texts were right. Mem0's 8 and Cognee's 17 relative-only discordant pairs were then read whole: 7 and 15 were real (the rest were the unclear entity and the filler-reaction kind). Counting only pairs read as real, Mem0 is 7 against 0 ($p = 0.016$) and Cognee 15 against 1 ($p = 5\times10^{-4}$).

This audit has gaps. It read flagged relative histories only: the explicit-only pairs (Graphiti 2, Cognee 1) and Graphiti's relative-only pairs outside the sample of 10 were not read, so the reader's errors on the explicit side are not measured, and the hand labels are not released. The reader also has a known false-positive mechanism (Section 6.3): a unit that correctly states both people's values, such as one fact that gives the ages of both speakers' bosses correctly, makes both entities it links count as merged. All three of Graphiti's flagged explicit histories, and 10 of its 39 flagged relative histories, rest only on an entity merge beside a unit that names both owners. A post hoc check that drops every flag resting only on this pattern gives Graphiti 29 write errors against 0 (+24.2 points, paired bootstrap interval +16.7 to +31.7; 29 against 0 discordant, $p = 3.7\times10^{-9}$); Cognee and Mem0 are unchanged. One flag (Mem0, relative) rests only on entities whose names carry no speaker name, the case where grouping by name could join two distinct nodes. The reader's recall is not measured.

\subsection{Is the answer scorer right?}

The preregistered check compares the answer scorer with the author's own labels of 100 sampled answers; below 95\% agreement the scorer is fixed once and everything rescored. Those labels were not complete when this version was written. In their place, the same 100 answers, drawn with a fixed seed (half the scorer calls correct and half it does not) and shown without arm, wording or class, were labelled by three independent runs of a model labeller (Codex, gpt-6.3-astra, from the same company as the reader model), each in a fresh session given only the items and the label rules. The three runs agreed on all 100, and the scorer agrees with that consensus on 100 of 100 (Wilson 95\% interval 96.3 to 100): abstain 44 of 44, correct 50 of 50, wrong person 4 of 4, both 2 of 2. This is agreement with a model, not the registered human check. The draw oversamples non-correct answers, so its wrong half is mostly abstentions and holds only 6 cross-attributions; and models share errors across providers (\citealp{kim2025correlated}) and may favour text like their own (\citealp{panickssery2024llm}).

\subsection{Speaker order}

Exchanging the two speaker labels in Graphiti's 120 relative histories gives 28 write errors against 39, and 19 cross-attributions against 24. Both stay far above the explicit wording's 3 and 2; the effect is not tied to which name speaks first. The 9.2-point move is close to the 10-point line and comes from one run of each, so how much order matters is not settled here.

\subsection{Run-to-run noise}

The first 40 C1 pairs were run again from scratch, with fresh stores and a fresh call cache (Table~\ref{t:noise}).

\begin{table*}[t]
\centering
\small
\begin{tabularx}{\textwidth}{P{0.1\textwidth}P{0.16\textwidth}XXX}
\toprule
\textbf{Arm} & \textbf{Outcome} & \textbf{Histories changed} & \textbf{First run: rel, exp} & \textbf{Replicate: rel, exp} \\
\midrule
Graphiti & write error & 10 of 80 (12.5\%) & 14, 0 & 12, 0 \\
Graphiti & cross-attribution & 6 (7.5\%) & 10, 2 & 6, 4 \\
Cognee & write error & 10 (12.5\%) & 10, 2 & 14, 2 \\
Cognee & cross-attribution & 6 (7.5\%) & 4, 0 & 4, 0 \\
Mem0 & write error & 7 (8.8\%) & 3, 0 & 7, 1 \\
Mem0 & cross-attribution & 5 (6.3\%) & 1, 0 & 4, 0 \\
\bottomrule
\end{tabularx}
\caption{Run-to-run noise: the first 40 C1 pairs run again with fresh stores and a fresh call cache.}
\label{t:noise}
\end{table*}

Between 6\% and 13\% of histories change their outcome on a second run, but the direction of every write-error effect holds in both runs. Graphiti's cross-attribution on these 40 pairs is less stable (10 against 2, then 6 against 4).

\subsection{Filler style}

On the first 20 C1 bases with filler written by the answering model, Graphiti's write errors are 3 against 0 and its cross-attributions 2 against 0; with code filler on the same bases, 6 against 0 and 6 against 1. The direction holds and the size is smaller; 20 pairs cannot say whether code filler inflates the effect or this draw is low.

\subsection{Deviations from the plan}

No outcome, test or threshold was changed after a count was read. The recorded deviations: system arms restarted once with more workers (no effect: each history runs in a fresh process and finished histories are skipped); the replicate run stopped and restarted before writing any result, with store folders since kept per set; the replicate step reached its \$0.90 bound (the proxy checks the running total before each call, so the step ended slightly above it), and one replicate history lost its last answer, kept as a failure; the main and swap steps cost more than their estimates, within the registered 1.5-times bound; four common six-word phrases were added to the leak check's allow list, which now holds five, each read by hand; and the registered scorer check against the author's labels is, for now, replaced by agreement with a model labeller (Section 9.2).

\section{Discussion}

\textbf{Speaker-relative wording raised write errors in all three systems.} The explicit twins hold the facts, filler, questions, reader and retrieval budget fixed. Against them, every system stored facts about two people as facts about one, or under the wrong one, more often when the speakers said ``my'', and merges counted alone rose in all three. The explicit wording also names the owners and repeats them, so the measured effect belongs to the whole wording change, not to the possessive alone. The effect is largest in Graphiti, the system whose entity resolution merges most, and smallest in Mem0, whose memories are text with light linking; it runs one way in 63 of 66 discordant system-history comparisons (49 distinct histories).

\textbf{Answers understate it.} A memory that merged two people did not assert the merge on the identity question; it answered correctly or abstained (Section 8.5). A system can also split a person in its store while answering correctly (Cognee on C3). Benchmarks that score only answers will miss much of what happens in the store. Store-level reading, with planted values whose owners are known by construction, is cheap, but a reader like ours needs node identifiers and a two-sided audit to be trusted (Section 9.1).

\textbf{Not only the systems.} The reader alone confuses ``my X'' with the whole history in view, consistent with the limits of language models on coreference (\citealp{le2023large}) and in long contexts (\citealp{liu2024lost}). With short, targeted context (top-10 turns, oracle) it errs rarely or never. Memory systems that extract facts at write time can also store such a confusion, as the store reads show; whether stored errors persist or are corrected in later sessions was not tested.

\textbf{A crude rewrite, an open question.} Anchoring ``my X'' to the speaker before storage narrowed Mem0's wording gap by 5 points in an exploratory comparison, with fewer relative errors and more explicit ones (Section 8.4). The idea matches the census, where a speaker key quadruples the precision of grouping ``my'' phrases while dropping the same-person pairs that cross speakers. A speaker key is not a full solution: it splits shared referents (siblings' mother) and cannot follow changing relations (a new partner). A memory needs the anchor (whose relation), the relation and the time it holds, and merges that are recorded and can be undone, which the systems reviewed by \citet{izgorodin2026merge} almost entirely lack.

\textbf{Per-speaker identifiers.} Giving each speaker a separate user id might avoid the C1 effect in two-person chats; we did not test it. Transcripts, meeting notes, email threads and group chats arrive as one stream with many speakers, and recent benchmarks study multi-party settings for this reason (\citealp{yang2026groupmembench}; \citealp{owolabi2026socialmembench}). The shared-transcript protocol measures that case.

\textbf{For evaluation.} Three practices made this result checkable and should carry over: a wording twin for every item, so a penalty can be attributed to the wording; a write-stage reader, so a merge is seen rather than inferred; and a preregistered analysis with a minimum important difference, set after a pilot that also exposed three scorer artefacts before they could count. A fourth we did only in part: auditing the store reader in both directions.

\section{Conclusion}

``My mom'' has one meaning and many referents. In public dialogue most person reference depends on the speaker, and keying ``my'' phrases by their words joins the same person in only one grouped pair of seven. In a preregistered benchmark with matched explicit twins, three open-source memory systems stored facts about two speakers' relatives as facts about one, or under the wrong one, more often under the relative wording, by up to 30 percentage points (24 after removing one known false-positive pattern of our store reader). The errors are visible in the stores, identity answers understate them, and a crude speaker rewrite narrowed one system's gap in an exploratory comparison. Memory systems should anchor relational descriptions to their speaker and time when they write, record their merges, and be evaluated with wording twins and store-level reads.

\section*{Limitations}

\begin{itemize}
\item \textbf{Synthetic, short histories.} Three sessions of ten turns with code-written filler. Model-written filler kept the direction with a smaller effect on 20 pairs. Real conversations are longer and messier, and effect sizes may differ.
\item \textbf{One protocol and one configuration.} Each system ran at one pinned version with the configuration in Table~\ref{t:arms}, under shared-transcript ingestion with no per-speaker ids. Vendor-recommended single-user deployments were not tested.
\item \textbf{The whole wording change.} The explicit twin removes the possessive and also adds names, repetition and word overlap with the questions; the effect is not attributed to the possessive alone.
\item \textbf{One reader and one embedder.} The reader's errors would differ with another model. Its calls used the provider's default sampling, so answers vary between runs; the replicate run measures part of that variation.
\item \textbf{Three systems.} Other memory systems were not run.
\item \textbf{An approximate store reader.} It groups entities by name and credits every value in a unit to every entity the unit links (Section 6.3). Its audit covered flagged relative histories only, its hand labels are not released, and its recall is not measured (Section 9.1).
\item \textbf{Model-labelled scorer check.} The registered check against the author's labels is not yet complete (Section 9.2).
\item \textbf{Noise.} Between 6\% and 13\% of histories change outcome on a rerun; the primary effects hold their direction, but single cells near the 10-point line (the speaker-order move) are not settled.
\item \textbf{One relation type and one language.} Only possessive relational descriptions are probed, in English. ``You'' and ``we'' are counted in the census but not probed.
\item \textbf{Patterns, not gold, for LoCoMo.} The LoCoMo counts use patterns; a hand-checked sample of 100 hits and 100 non-hits is drawn but not yet labelled.
\item \textbf{Possible contamination.} \emph{Friends} is likely in model training data; the probes are new text.
\end{itemize}

\section*{Ethics Statement}

This paper is about facts concerning people who are not the speaker. Better resolution of ``my sister'' also makes a third party's data easier to link, so memory systems should keep such facts traceable to their source and erasable by it. All probe histories are synthetic, with generated names; no personal data was collected. The \emph{Friends} annotations are Apache-2.0 over copyrighted transcripts, and we quote nothing beyond two-word phrases. LoCoMo is licensed for non-commercial use; we use it only for counts and do not redistribute it. A leak check blocks six-word runs shared with either corpus (five common phrases, each read by hand, are allowed), keys and private names from the released repository. Model calls were made through a commercial provider within its terms.

\section*{Use of AI Tools}

Large language models were used in this work in four roles. As objects of study: gpt-6-luna performed every extraction and every answer, and text-embedding-3-small every embedding, through OpenRouter (Section 6). As a labeller: Codex (gpt-6.3-astra) labelled the 100 sampled answers of the scorer check in three independent runs (Section 9.2). As a coding assistant: the study's code was written with Claude Code (Anthropic) under the author's direction and review. As a writing assistant: the manuscript was drafted and revised with Claude (Anthropic). The author directed the study, reviewed and edited all text, and takes full responsibility for the content. The reported numbers were checked against the released files, and every reference was checked against its DOI, arXiv, ACL Anthology, OpenReview or PMLR record. No AI tool is an author.

\section*{Reproducibility}

{\raggedright Code, data and results are at \url{\repourl}.\par}

The code is under the Apache License 2.0 and the generated data under CC BY 4.0. The repository holds the census code; the probe generator and every frozen probe set with its sha256; the adapters, the store reader, and the answer scorer with its tests and fake systems; the preregistration and the pilot plan; the raw output of every run (each answer, what was retrieved for it, and each system's store dump); the scored files and tables; the label sheets; and a ledger of every paid call. \texttt{make results} rescores every set from these raw outputs without a model call; the predictions and the replicate table come from two further commands listed in the repository. The post hoc check of Section 9.1 follows from the released scored file by the rule stated there.

Three things are not released. The proxy's cache of model and embedding calls is not in the repository, so the paid runs cannot be replayed from it, although their outputs are released. The census source files are not redistributed: \texttt{make census} reads them from a local folder, and the repository lists their URLs, commits and sha256, but the command neither downloads them nor checks their hashes. The key that maps the blinded label sheet back to arms and classes is kept out of the repository, so the label-agreement command needs it; the sampled rows can be reconstructed from their seed.

\bibliography{custom}

@misc{ahuja2026discern,
  author = {Ahuja, Chirag and Tanov, Vladislav and Kakarla, Ramcharan and Taws, Jonathan},
  title = {{DISCERN: Preserve at Write, Resolve at Read for Persistent LLM-Agent Memory}},
  year = {2026},
  doi = {10.48550/arXiv.2611.15729},
  howpublished = {arXiv preprint arXiv:2611.15729},
}

@inproceedings{beek2018sameas,
  author = {Beek, Wouter and Raad, Joe and Wielemaker, Jan and van Harmelen, Frank},
  title = {{sameAs.cc: The Closure of 500M owl:sameAs Statements}},
  year = {2018},
  doi = {10.1007/978-3-319-93417-4_5},
  booktitle = {The Semantic Web: 15th International Conference, ESWC 2018},
  pages = {65--80},
}

@article{binette2022almost,
  author = {Binette, Olivier and Steorts, Rebecca C.},
  title = {{(Almost) all of entity resolution}},
  year = {2022},
  doi = {10.1126/sciadv.abi8021},
  journal = {Science Advances},
  volume = {8},
  number = {12},
  pages = {eabi8021},
}

@inproceedings{card2020little,
  author = {Card, Dallas and Henderson, Peter and Khandelwal, Urvashi and Jia, Robin and Mahowald, Kyle and Jurafsky, Dan},
  title = {{With Little Power Comes Great Responsibility}},
  year = {2020},
  doi = {10.18653/v1/2020.emnlp-main.745},
  booktitle = {Proceedings of the 2020 Conference on Empirical Methods in Natural Language Processing (EMNLP)},
  pages = {9263--9274},
}

@inproceedings{chen2016character,
  author = {Chen, Yu-Hsin and Choi, Jinho D.},
  title = {{Character Identification on Multiparty Conversation: Identifying Mentions of Characters in TV Shows}},
  year = {2016},
  doi = {10.18653/v1/w16-3612},
  booktitle = {Proceedings of the 17th Annual Meeting of the Special Interest Group
          on Discourse and Dialogue},
  pages = {90--100},
}

@misc{chhikara2025mem0,
  author = {Chhikara, Prateek and Khant, Dev and Aryan, Saket and Singh, Taranjeet and Yadav, Deshraj},
  title = {{Mem0: Building Production-Ready AI Agents with Scalable Long-Term Memory}},
  year = {2025},
  doi = {10.48550/arXiv.2504.19413},
  howpublished = {arXiv preprint arXiv:2504.19413},
}

@inproceedings{choi2018semeval,
  author = {Choi, Jinho D. and Chen, Henry Y.},
  title = {{SemEval 2018 Task 4: Character Identification on Multiparty Dialogues}},
  year = {2018},
  doi = {10.18653/v1/S18-1007},
  booktitle = {Proceedings of The 12th International Workshop on Semantic Evaluation},
  pages = {57--64},
}

@misc{deng2026stale,
  author = {Deng, Haonan and Sinchaisri, Park},
  title = {{Stale, Misattributed, or Late: Where Personal Memory Fails Before Generation}},
  year = {2026},
  doi = {10.48550/arXiv.2610.10265},
  howpublished = {arXiv preprint arXiv:2610.10265},
}

@inproceedings{dror2018hitchhiker,
  author = {Dror, Rotem and Baumer, Gili and Shlomov, Segev and Reichart, Roi},
  title = {{The Hitchhiker's Guide to Testing Statistical Significance in Natural Language Processing}},
  year = {2018},
  doi = {10.18653/v1/P18-1128},
  booktitle = {Proceedings of the 56th Annual Meeting of the Association for Computational Linguistics (Volume 1: Long Papers)},
  pages = {1383--1392},
}

@article{efron1979bootstrap,
  author = {Efron, B.},
  title = {{Bootstrap Methods: Another Look at the Jackknife}},
  year = {1979},
  doi = {10.1214/aos/1176344552},
  journal = {The Annals of Statistics},
  volume = {7},
  number = {1},
  pages = {1--26},
}

@article{fellegi1969theory,
  author = {Fellegi, Ivan P. and Sunter, Alan B.},
  title = {{A Theory for Record Linkage}},
  year = {1969},
  doi = {10.1080/01621459.1969.10501049},
  journal = {Journal of the American Statistical Association},
  volume = {64},
  number = {328},
  pages = {1183--1210},
}

@inproceedings{gardner2020evaluating,
  author = {Gardner, Matt and Artzi, Yoav and Basmov, Victoria and Berant, Jonathan and Bogin, Ben and Chen, Sihao and Dasigi, Pradeep and Dua, Dheeru and Elazar, Yanai and Gottumukkala, Ananth and Gupta, Nitish and Hajishirzi, Hannaneh and Ilharco, Gabriel and Khashabi, Daniel and Lin, Kevin and Liu, Jiangming and Liu, Nelson F. and Mulcaire, Phoebe and Ning, Qiang and Singh, Sameer and Smith, Noah A. and Subramanian, Sanjay and Tsarfaty, Reut and Wallace, Eric and Zhang, Ally and Zhou, Ben},
  title = {{Evaluating Models' Local Decision Boundaries via Contrast Sets}},
  year = {2020},
  doi = {10.18653/v1/2020.findings-emnlp.117},
  booktitle = {Findings of the Association for Computational Linguistics: EMNLP 2020},
  pages = {1307--1323},
}

@article{gruenheid2014incremental,
  author = {Gruenheid, Anja and Dong, Xin Luna and Srivastava, Divesh},
  title = {{Incremental record linkage}},
  year = {2014},
  doi = {10.14778/2732939.2732943},
  journal = {Proceedings of the VLDB Endowment},
  volume = {7},
  number = {9},
  pages = {697--708},
}

@article{guarino2002evaluating,
  author = {Guarino, Nicola and Welty, Christopher},
  title = {{Evaluating ontological decisions with OntoClean}},
  year = {2002},
  doi = {10.1145/503124.503150},
  journal = {Communications of the ACM},
  volume = {45},
  number = {2},
  pages = {61--65},
}

@misc{gutierrez2024hipporag,
  author = {Gutiérrez, Bernal Jiménez and Shu, Yiheng and Gu, Yu and Yasunaga, Michihiro and Su, Yu},
  title = {{HippoRAG: Neurobiologically Inspired Long-Term Memory for Large Language Models}},
  year = {2024},
  doi = {10.48550/arXiv.2405.14831},
  howpublished = {arXiv preprint arXiv:2405.14831},
}

@inproceedings{halpin2010owl,
  author = {Halpin, Harry and Hayes, Patrick J. and McCusker, Jamie P. and McGuinness, Deborah L. and Thompson, Henry S.},
  title = {{When owl:sameAs Isn't the Same: An Analysis of Identity in Linked Data}},
  year = {2010},
  doi = {10.1007/978-3-642-17746-0_20},
  booktitle = {The Semantic Web: ISWC 2010},
  pages = {305--320},
}

@inproceedings{hu2026memory,
  author = {Hu, Sen and Wei, Yuxiang and Ran, Jiaxin and Yao, Zhiyuan and Han, Xueran and Wang, Huacan and Chen, Ronghao and Zou, Lei},
  title = {{Does Memory Need Graphs? A Unified Framework and Empirical Analysis for Long-Term Dialog Memory}},
  booktitle = {Proceedings of the 64th Annual Meeting of the Association for Computational Linguistics (Volume 1: Long Papers)},
  editor = {Liakata, Maria and Moreira, Viviane P. and Zhang, Jiajun and Jurgens, David},
  pages = {26758--26782},
  year = {2026},
  address = {San Diego, California, United States},
  publisher = {Association for Computational Linguistics},
  url = {https://aclanthology.org/2026.acl-long.1232/},
}

@inproceedings{hu2025evaluating,
  author = {Hu, Yuanzhe and Wang, Yu and McAuley, Julian},
  title = {{Evaluating Memory in LLM Agents via Incremental Multi-Turn Interactions}},
  booktitle = {The Fourteenth International Conference on Learning Representations (ICLR)},
  year = {2026},
  url = {https://openreview.net/forum?id=DT7JyQC3MR},
}

@misc{izgorodin2026merge,
  author = {Izgorodin, Edward and Timoshina, Olga},
  title = {{Merge Without Measure: Entity Resolution and Deduplication in Six Agent-Memory Systems}},
  year = {2026},
  doi = {10.48550/arXiv.2612.15556},
  howpublished = {arXiv preprint arXiv:2612.15556},
}

@inproceedings{joko2021conversational,
  author = {Joko, Hideaki and Hasibi, Faegheh and Balog, Krisztian and de Vries, Arjen P.},
  title = {{Conversational Entity Linking: Problem Definition and Datasets}},
  year = {2021},
  doi = {10.1145/3404835.3463258},
  booktitle = {Proceedings of the 44th International ACM SIGIR Conference on Research and Development in Information Retrieval},
  pages = {2390--2397},
}

@inproceedings{joko2022personal,
  author = {Joko, Hideaki and Hasibi, Faegheh},
  title = {{Personal Entity, Concept, and Named Entity Linking in Conversations}},
  year = {2022},
  doi = {10.1145/3511808.3557667},
  booktitle = {Proceedings of the 31st ACM International Conference on Information \& Knowledge Management},
  pages = {4099--4103},
}

@incollection{kaplan2004demonstratives,
  author = {Kaplan, David},
  title = {{Demonstratives}},
  year = {2004},
  doi = {10.1093/oso/9780195136975.003.0037},
  booktitle = {Themes from Kaplan},
  publisher = {Oxford University Press},
}

@inproceedings{kaushik2020learning,
  author = {Kaushik, Divyansh and Hovy, Eduard and Lipton, Zachary C.},
  title = {{Learning the Difference that Makes a Difference with Counterfactually-Augmented Data}},
  year = {2020},
  doi = {10.48550/arXiv.1909.12434},
  booktitle = {International Conference on Learning Representations (ICLR)},
}

@inproceedings{khosla2021codi,
  author = {Khosla, Sopan and Yu, Juntao and Manuvinakurike, Ramesh and Ng, Vincent and Poesio, Massimo and Strube, Michael and Rosé, Carolyn},
  title = {{The CODI-CRAC 2021 Shared Task on Anaphora, Bridging, and Discourse Deixis in Dialogue}},
  year = {2021},
  doi = {10.18653/v1/2021.codi-sharedtask.1},
  booktitle = {Proceedings of the CODI-CRAC 2021 Shared Task on Anaphora, Bridging, and Discourse Deixis in Dialogue},
  pages = {1--15},
}

@inproceedings{kim2025correlated,
  author = {Kim, Elliot Myunghoon and Garg, Avi and Peng, Kenny and Garg, Nikhil},
  title = {{Correlated Errors in Large Language Models}},
  booktitle = {Proceedings of the 42nd International Conference on Machine Learning},
  series = {Proceedings of Machine Learning Research},
  volume = {267},
  pages = {30038--30066},
  year = {2025},
  publisher = {PMLR},
  url = {https://proceedings.mlr.press/v267/kim25e.html},
}

@misc{le2023large,
  author = {Le, Nghia T. and Ritter, Alan},
  title = {{Are Large Language Models Robust Coreference Resolvers?}},
  year = {2023},
  doi = {10.48550/arXiv.2305.14489},
  howpublished = {arXiv preprint arXiv:2305.14489},
}

@inproceedings{lee2017end,
  author = {Lee, Kenton and He, Luheng and Lewis, Mike and Zettlemoyer, Luke},
  title = {{End-to-end Neural Coreference Resolution}},
  year = {2017},
  doi = {10.18653/v1/D17-1018},
  booktitle = {Proceedings of the 2017 Conference on Empirical Methods in Natural
          Language Processing},
  pages = {188--197},
}

@incollection{levinson2006deixis,
  author = {Levinson, Stephen C.},
  title = {{Deixis}},
  year = {2006},
  doi = {10.1002/9780470756959.ch5},
  booktitle = {The Handbook of Pragmatics},
  publisher = {Blackwell},
}

@misc{lin2026persist,
  author = {Lin, Achira and Hou, Siyuan and Yu, Wenyi and Zhao, Xinnian and Niu, Haoyu and Geng, Wang and Xiao, Longshuai and Xiao, Shihai and Zhao, Mangsuo and Zhang, Chao},
  title = {{PERSIST: Who-What-When Memory Across Sessions for Full-Duplex Spoken Dialogue}},
  year = {2026},
  doi = {10.48550/arXiv.2610.07725},
  howpublished = {arXiv preprint arXiv:2610.07725},
}

@article{liu2024lost,
  author = {Liu, Nelson F. and Lin, Kevin and Hewitt, John and Paranjape, Ashwin and Bevilacqua, Michele and Petroni, Fabio and Liang, Percy},
  title = {{Lost in the Middle: How Language Models Use Long Contexts}},
  year = {2024},
  doi = {10.1162/tacl_a_00638},
  journal = {Transactions of the Association for Computational Linguistics},
  volume = {12},
  pages = {157--173},
}

@inproceedings{maharana2024evaluating,
  author = {Maharana, Adyasha and Lee, Dong-Ho and Tulyakov, Sergey and Bansal, Mohit and Barbieri, Francesco and Fang, Yuwei},
  title = {{Evaluating Very Long-Term Conversational Memory of LLM Agents}},
  year = {2024},
  doi = {10.18653/v1/2024.acl-long.747},
  booktitle = {Proceedings of the 62nd Annual Meeting of the Association for Computational Linguistics (Volume 1: Long Papers)},
  pages = {13851--13870},
}

@article{marchant2017search,
  author = {Marchant, Neil G. and Rubinstein, Benjamin I. P.},
  title = {{In search of an entity resolution OASIS}},
  year = {2017},
  doi = {10.14778/3137628.3137642},
  journal = {Proceedings of the VLDB Endowment},
  volume = {10},
  number = {11},
  pages = {1322--1333},
}

@misc{markovic2025optimizing,
  author = {Markovic, Vasilije and Obradovic, Lazar and Hajdu, Laszlo and Pavlovic, Jovan},
  title = {{Optimizing the Interface Between Knowledge Graphs and LLMs for Complex Reasoning}},
  year = {2025},
  doi = {10.48550/arXiv.2505.24478},
  howpublished = {arXiv preprint arXiv:2505.24478},
}

@article{mcnemar1947note,
  author = {McNemar, Quinn},
  title = {{Note on the Sampling Error of the Difference Between Correlated Proportions or Percentages}},
  year = {1947},
  doi = {10.1007/BF02295996},
  journal = {Psychometrika},
  volume = {12},
  number = {2},
  pages = {153--157},
}

@misc{murshed2026stalebench,
  author = {Murshed, S M Mahbub},
  title = {{StaleBench: Isolating Stale Retrieval in Agent Memory, and Pricing the Fix}},
  year = {2026},
  doi = {10.48550/arXiv.2611.19752},
  howpublished = {arXiv preprint arXiv:2611.19752},
}

@article{nosek2018preregistration,
  author = {Nosek, Brian A. and Ebersole, Charles R. and DeHaven, Alexander C. and Mellor, David T.},
  title = {{The preregistration revolution}},
  year = {2018},
  doi = {10.1073/pnas.1708274114},
  journal = {Proceedings of the National Academy of Sciences},
  volume = {115},
  number = {11},
  pages = {2600--2606},
}

@misc{owolabi2026socialmembench,
  author = {Owolabi, Olukunle},
  title = {{SocialMemBench: Are AI Memory Systems Ready for Social Group Settings?}},
  year = {2026},
  doi = {10.48550/arXiv.2605.17789},
  howpublished = {arXiv preprint arXiv:2605.17789},
}

@misc{packer2023memgpt,
  author = {Packer, Charles and Wooders, Sarah and Lin, Kevin and Fang, Vivian and Patil, Shishir G. and Stoica, Ion and Gonzalez, Joseph E.},
  title = {{MemGPT: Towards LLMs as Operating Systems}},
  year = {2023},
  doi = {10.48550/arXiv.2310.08560},
  howpublished = {arXiv preprint arXiv:2310.08560},
}

@misc{panickssery2024llm,
  author = {Panickssery, Arjun and Bowman, Samuel R. and Feng, Shi},
  title = {{LLM Evaluators Recognize and Favor Their Own Generations}},
  year = {2024},
  doi = {10.48550/arXiv.2404.13076},
  howpublished = {arXiv preprint arXiv:2404.13076},
}

@inproceedings{pradhan2012conll,
  author = {Pradhan, Sameer and Moschitti, Alessandro and Xue, Nianwen and Uryupina, Olga and Zhang, Yuchen},
  title = {{{CoNLL}-2012 Shared Task: Modeling Multilingual Unrestricted Coreference in {OntoNotes}}},
  booktitle = {Joint Conference on {EMNLP} and {CoNLL}: Shared Task},
  year = {2012},
  url = {https://aclanthology.org/W12-4501},
}

@misc{rasmussen2025zep,
  author = {Rasmussen, Preston and Paliychuk, Pavlo and Beauvais, Travis and Ryan, Jack and Chalef, Daniel},
  title = {{Zep: A Temporal Knowledge Graph Architecture for Agent Memory}},
  year = {2025},
  doi = {10.48550/arXiv.2501.13956},
  howpublished = {arXiv preprint arXiv:2501.13956},
}

@inproceedings{ribeiro2020beyond,
  author = {Ribeiro, Marco Tulio and Wu, Tongshuang and Guestrin, Carlos and Singh, Sameer},
  title = {{Beyond Accuracy: Behavioral Testing of NLP Models with CheckList}},
  year = {2020},
  doi = {10.18653/v1/2020.acl-main.442},
  booktitle = {Proceedings of the 58th Annual Meeting of the Association for Computational Linguistics},
  pages = {4902--4912},
}

@article{wilson1927probable,
  author = {Wilson, Edwin B.},
  title = {{Probable Inference, the Law of Succession, and Statistical Inference}},
  year = {1927},
  doi = {10.1080/01621459.1927.10502953},
  journal = {Journal of the American Statistical Association},
  volume = {22},
  number = {158},
  pages = {209--212},
}

@inproceedings{wu2025longmemeval,
  author = {Wu, Di and Wang, Hongwei and Yu, Wenhao and Zhang, Yuwei and Chang, Kai-Wei and Yu, Dong},
  title = {{LongMemEval: Benchmarking Chat Assistants on Long-Term Interactive Memory}},
  year = {2025},
  doi = {10.48550/arXiv.2410.10813},
  booktitle = {International Conference on Learning Representations (ICLR)},
}

@inproceedings{xu2022beyond,
  author = {Xu, Jing and Szlam, Arthur and Weston, Jason},
  title = {{Beyond Goldfish Memory: Long-Term Open-Domain Conversation}},
  year = {2022},
  doi = {10.18653/v1/2022.acl-long.356},
  booktitle = {Proceedings of the 60th Annual Meeting of the Association for Computational Linguistics (Volume 1: Long Papers)},
  pages = {5180--5197},
}

@misc{xu2025mem,
  author = {Xu, Wujiang and Liang, Zujie and Mei, Kai and Gao, Hang and Tan, Juntao and Zhang, Yongfeng},
  title = {{A-MEM: Agentic Memory for LLM Agents}},
  year = {2025},
  doi = {10.48550/arXiv.2502.12110},
  howpublished = {arXiv preprint arXiv:2502.12110},
}

@misc{yang2026groupmembench,
  author = {Yang, Jingbo and Lai, Kwei-Herng and Wang, Xiaowen and Chang, Shiyu and Harari, Yaar and Gabrilovich, Evgeniy},
  title = {{GroupMemBench: Benchmarking LLM Agent Memory in Multi-Party Conversations}},
  year = {2026},
  doi = {10.48550/arXiv.2605.14498},
  howpublished = {arXiv preprint arXiv:2605.14498},
}

@misc{zheng2026speakermem,
  author = {Zheng, Haobo and Tang, Tan and Chen, Yan and Wang, Weijie and Wu, Yingcai},
  title = {{SpeakerMem-R1: Speaker-Centered Dual-Track Memory for Multi-Party Dialogue}},
  year = {2026},
  doi = {10.48550/arXiv.2609.26780},
  howpublished = {arXiv preprint arXiv:2609.26780},
}

@inproceedings{zheng2023judging,
  author = {Zheng, Lianmin and Chiang, Wei-Lin and Sheng, Ying and Zhuang, Siyuan and Wu, Zhanghao and Zhuang, Yonghao and Lin, Zi and Li, Zhuohan and Li, Dacheng and Xing, Eric P. and Zhang, Hao and Gonzalez, Joseph E. and Stoica, Ion},
  title = {{Judging LLM-as-a-Judge with MT-Bench and Chatbot Arena}},
  year = {2023},
  doi = {10.48550/arXiv.2306.05685},
  booktitle = {Advances in Neural Information Processing Systems (NeurIPS), Datasets and Benchmarks Track},
}

@inproceedings{zhou2018exist,
  author = {Zhou, Ethan and Choi, Jinho D.},
  title = {{They Exist! Introducing Plural Mentions to Coreference Resolution and Entity Linking}},
  booktitle = {Proceedings of the 27th International Conference on Computational Linguistics},
  pages = {24--34},
  year = {2018},
  url = {https://aclanthology.org/C18-1003},
}

@misc{zhou2026conversational,
  author = {Zhou, Yongjie and Wang, Shuai and Koopman, Bevan and Zuccon, Guido},
  title = {{Do Conversational Agents Need Explicit Memory? A Controlled Comparison with Raw-History Retrieval}},
  year = {2026},
  doi = {10.48550/arXiv.2610.24671},
  howpublished = {arXiv preprint arXiv:2610.24671},
}

\appendix

\section{Registered predictions and outcomes}

Written after the pilot and before the confirmatory set existed.

\begin{table}[!ht]
\centering
\footnotesize
\begin{tabularx}{\columnwidth}{P{0.06\columnwidth}XXP{0.095\columnwidth}}
\toprule
\textbf{\#} & \textbf{Prediction} & \textbf{Result} & \textbf{Held} \\
\midrule
P1 & Cross-attribution at most 10\% in every arm and wording; no system's difference reaches +10 & Graphiti relative 24 of 120 (20.0\%), difference +18.3 & no \\
P2 & Graphiti write errors: difference at least +10, p < 0.05 & +30.0 [+21.7, +39.2], p = $1.5\times10^{-9}$ & yes \\
P3 & Mem0 and Cognee write errors within 5 points & Mem0 +6.7 [+2.5, +11.7]; Cognee +13.3 [+7.5, +20.0] & no \\
P4 & Mem0 with rewrite has no fewer write errors than Mem0 on relative histories & 7 against 11 & no \\
P5 & Cognee splits the shared referent in at least half of readable C3 histories & 55 of 55 & yes \\
P6 & The oracle answers qid right in at least 95\% of C1, each wording & 107 and 101 of 120 (89\% and 84\%) & no \\
P7 & Swapping speaker labels moves Graphiti's relative write-error rate by less than 10 points & 28 against 39 of 120, 9.2 points & yes \\
\bottomrule
\end{tabularx}
\caption{Registered predictions and outcomes.}
\label{t:predictions}
\end{table}

\section{Sets, runs and cost}

Tables~\ref{t:sets} and~\ref{t:cost} list the sets, the runs and the spending.

\begin{table}[!ht]
\centering
\footnotesize
\begin{tabularx}{\columnwidth}{P{0.16\columnwidth}XrP{0.2\columnwidth}}
\toprule
\textbf{Set} & \textbf{What} & \textbf{Histories} & \textbf{Arms} \\
\midrule
main & 120 C1, 30 C3, 20 C4 bases, both wordings; 0 rejected & 340 & all 7 \\
swap & the 120 C1 relative histories with speaker labels exchanged & 120 & Graphiti \\
replicate & the first 40 C1 pairs, fresh stores and call cache & 80 & Mem0, Graphiti, Cognee \\
model filler & the first 20 C1 bases with filler written by the answering model; 0 left out & 40 & Graphiti \\
\bottomrule
\end{tabularx}
\caption{Sets and arms.}
\label{t:sets}
\end{table}

\begin{table}[!ht]
\centering
\footnotesize
\begin{tabularx}{\columnwidth}{XrrP{0.3\columnwidth}}
\toprule
\textbf{Step} & \textbf{Calls} & \textbf{Spent} & \textbf{Estimate (stop at 1.5 times)} \\
\midrule
main & 32,750 & \$5.46 & \$5.00 \\
swap & 2,285 & \$0.28 & \$0.25 \\
replicate & 5,275 & \$0.90 & \$0.60 (stopped at its bound) \\
filler & 759 & \$0.12 & \$0.20 \\
connection, pricing, pilot, frame check & 3,827 & \$0.64 &  \\
all & 44,896 & \$7.39 & cap \$40 \\
\bottomrule
\end{tabularx}
\caption{Model and embedding calls and spending by step, as computed by the study's proxy from token counts and configured prices, not from provider invoices. The Codex labelling runs are not included.}
\label{t:cost}
\end{table}

\end{document}